\documentclass[10pt,twocolumn,letterpaper]{article}

\usepackage{cvpr}              
\usepackage[table]{xcolor}
\usepackage{array}

\definecolor{repractblue}{RGB}{235,245,246}

\usepackage{cuted}
\usepackage{caption}

\definecolor{cvprblue}{rgb}{0.21,0.49,0.74}
\usepackage[pagebackref,breaklinks,colorlinks,allcolors=cvprblue]{hyperref}

\def\confName{CVPR}
\def\confYear{2027}

\title{Practice to Recover, Learn to Practice: Recursive Self-Improvement of Assembly Recovery through Real-to-Sim Practice}

\author{
Zhiling Chen\textsuperscript{1}\quad
Jingzhan Ge\textsuperscript{1}\quad
Guanxiang Jing\textsuperscript{1}\quad
Ruimin Chen\textsuperscript{1}\quad
Mohsen Imani\textsuperscript{2}\quad
Farhad Imani\textsuperscript{1}
\\[6pt]
\textsuperscript{1}University of Connecticut\quad
\textsuperscript{2}University of California, Irvine
\\[6pt]
Project page: 
\href{https://repract.github.io/}
{\texttt{https://repract.github.io/}}
}

\begin{document}
\maketitle

\begin{strip}
    \centering
    \includegraphics[width=\linewidth]{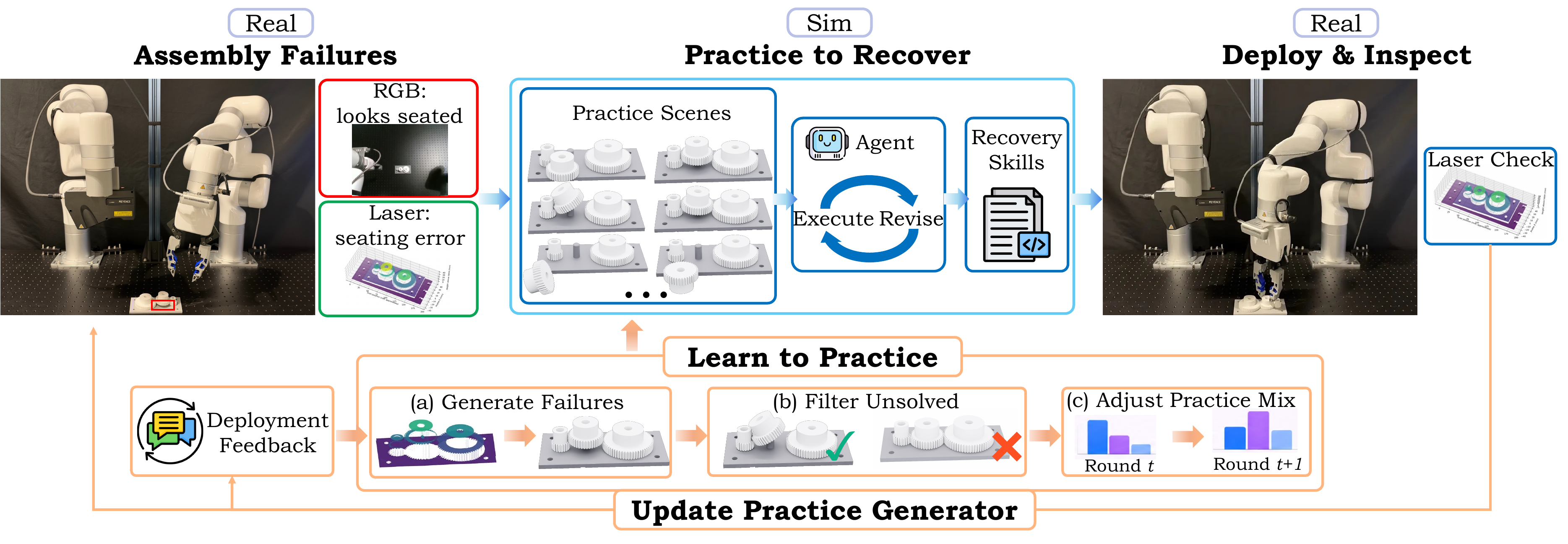}

    \captionsetup{hypcap=false}
    \captionof{figure}{
        \textbf{Practice to Recover, Learn to Practice.}
         An assembly may appear successful in RGB observations while laser inspection reveals a seating error. RePract uses real-world failures to generate diverse recovery scenarios in simulation, where coding agents practice and improve recovery programs. The selected program is deployed and evaluated on the robot. Subsequent deployment failures and recovery results guide the next round of practice by selecting relevant simulation conditions, prioritizing unresolved failures, and adjusting the practice distribution. This closed loop improves both recovery skills and the practice that develops them.
    }
    \label{fig:teaser}
    \captionsetup{hypcap=true}
\end{strip}

\begin{abstract}
Precision assembly can leave parts tilted or partially seated even when
visual observations suggest success. Learning to recover requires practice that captures these physical failures and adapts to the robot's changing capabilities. We present \textbf{RePract}, a real-to-sim-to-real framework that couples recovery skill learning with adaptive practice generation. Starting from a frozen nominal assembly program, RePract uses laser inspection to identify geometric deviations and collect deployment failure records. These records guide the selection of simulation models whose rollouts reproduce the observed failure classes. Executing the nominal program from perturbed layouts in the selected models generates recovery states, with practice prioritizing those the current recovery program cannot solve. 
Independent coding agents refine candidate recovery programs, and held-out simulation states select the program for the next round.
RePract then updates the practice generator: recovery gains in simulation
and reductions in corresponding deployment failures jointly guide simulation model sampling, while remaining failure frequencies determine practice allocation. This \emph{practice to recover, learn to practice} loop connects recovery improvement with adaptation of the experience used for subsequent learning. Across six precision assembly tasks, RePract achieves 71.7\% success in sim-to-sim evaluation from Isaac Sim to MuJoCo, compared with 52.3\% for the strongest baseline. On physical robots, one round of recovery practice achieves 8/10 successes on Gear Mesh Insertion and 10/10 on Dual-Shaft Cover Assembly.
\end{abstract}    
\section{Introduction}
\label{sec:introduction}

A self-improving robot should turn deployment failures into capabilities that
make future attempts more reliable. Recent agentic systems use
execution feedback to revise robot programs, accumulate reusable skills, and
conduct autonomous experiments~\cite{liang2023code,liu2023reflect,lu2026aspire,xiao2026enpire}.
Simulation extends this process through repeatable practice before physical
deployment~\cite{wang2026reconstruct}. In precision assembly, continued improvement
requires translating the contact failures encountered in reality into targeted
learning opportunities. This raises a central question: \emph{how can a robot
use its remaining physical failures to improve both its recovery skills and
the practice that develops them?}

Consider a robot that learns to install a gear onto a shaft in simulation.
Differences in geometry, calibration, and contact dynamics can leave the gear
tilted or partially seated during physical
deployment~\cite{tang2023industreal,tang2024automate,ren2023adaptsim}.
Recovery may require realignment, rotation, or lifting and reinstalling the
part. Yet the assembly may appear complete in RGB observations, and
vision-language models can mistake contact-rich assembly failures for
success~\cite{navasardyan2026failbench}. Such false acceptance can exclude
unresolved failures from subsequent learning~\cite{wan2026no}.
We use post-release laser profilometry~\cite{chen2025scanbot} to measure
seating height, tilt, and lateral displacement. Recovery runs when inspection
cannot confirm completion, and the recorded deviations provide feedback
for subsequent practice.

Turning this feedback into effective practice requires deciding which
simulated failures matter. Prior work develops recovery skills in simulation,
adapts simulation through physical experience, and generates practice around
deployment failures~\cite{liu2026recova,hu2026simex,yu2026f4r}.
Adaptive curricula further connect practice selection to evolving robot
capabilities~\cite{zhang2026balanced,zhao2026roboace}.
For precision assembly, practice should reflect failures that still occur,
target states the current recovery program cannot solve, and support
improvements that transfer to deployment. Our insight is to use measured
residual failures to guide simulation model selection and recovery outcomes
to adapt the distribution of subsequent practice.

We introduce \textbf{RePract}, a framework for self-improving assembly recovery through adaptive simulation practice, as illustrated in Fig.~\ref{fig:teaser}. A coding agent first develops a nominal
assembly program in simulation and then freezes it.
Deployment records guide the selection of simulation models with varied
physical and sensing parameters, favoring those whose rollouts of the current deployed system match the observed failure-class distribution. The selected models execute the frozen nominal program from perturbed layouts to generate recovery states. Practice prioritizes states that the current recovery program cannot solve, while retaining solved cases to preserve earlier skills. Independent coding agents revise candidate recovery programs under matched practice budgets, and held-out simulation states select the program for the next round.

RePract also updates the practice generator using feedback from successive
rounds. Practice credit combines whether previously unsolved states become
recoverable with reductions in the deployment frequency of their failure
classes. Higher-credit models guide subsequent model sampling, while
remaining failure frequencies determine practice allocation. The search
expands when recurring failures are absent from candidate simulations or
simulated learning does not reduce the corresponding deployment failures.
Recovery improvement therefore changes which failures need practice, and
generator updates change the experience available for further recovery
learning. This \emph{practice to recover, learn to practice} loop connects
skill improvement with adaptation of the learning process~\cite{luo2026toward}.

Across six precision assembly tasks, RePract achieves 71.7\% success in
sim-to-sim evaluation from Isaac Sim to MuJoCo~\cite{todorov2012mujoco}, compared with 52.3\% for
the strongest baseline. Round-wise analyses show improving recovery
performance and continued generation of practice states that remain unsolved
by the current program. On physical robots, one round of recovery practice
achieves 8/10 successes on Gear Mesh Insertion and 10/10 on Dual-Shaft
Cover Assembly.

Our main contributions are:
\begin{itemize}
    \item We introduce a measurement-grounded, real-to-sim-to-real
    framework for self-improving robotic assembly recovery,
    enabling robots to learn from contact failures identified
    through physical inspection.

    \item We develop an adaptive practice generator that expands a small number of recorded failures into recovery practice states by filtering simulation models for consistency with observed failure classes, and that reallocates practice using residual failures and deployment feedback. We study its effect in a controlled comparison.

    \item We evaluate RePract on six precision assembly tasks
    across independent simulators and two real-world tasks,
    achieving 71.7\% success in sim-to-sim evaluation and
    8/10 and 10/10 successes on physical robots, respectively.
\end{itemize}

\section{Related Work}
\label{sec:related work}

\subsection{Agentic Robot Self-Improvement}

Language-model agents enable robots to generate executable programs
and improve behaviors through execution feedback
~\cite{liang2023code,liu2023reflect}.
Recent approaches extend these capabilities through iterative
skill refinement and real-world experimentation
~\cite{lu2026aspire,xiao2026enpire},
self-directed exploration and persistent policy repositories
~\cite{zhang2026playful,elmaaroufi2026rho},
and simulation-based practice with reusable skill updates
~\cite{wang2026reconstruct}.
Other work jointly evolves embodied skills and their execution
harness~\cite{wang2026self}.
Physical recursive self-improvement further emphasizes improving
not only robot capabilities but also the processes that develop
them~\cite{zhou2026improves}.
RePract builds on this direction by updating both the assembly recovery programs and the practice generator that supplies their practice.

\begin{figure*}[t]
  \centering
  \includegraphics[width=\linewidth]{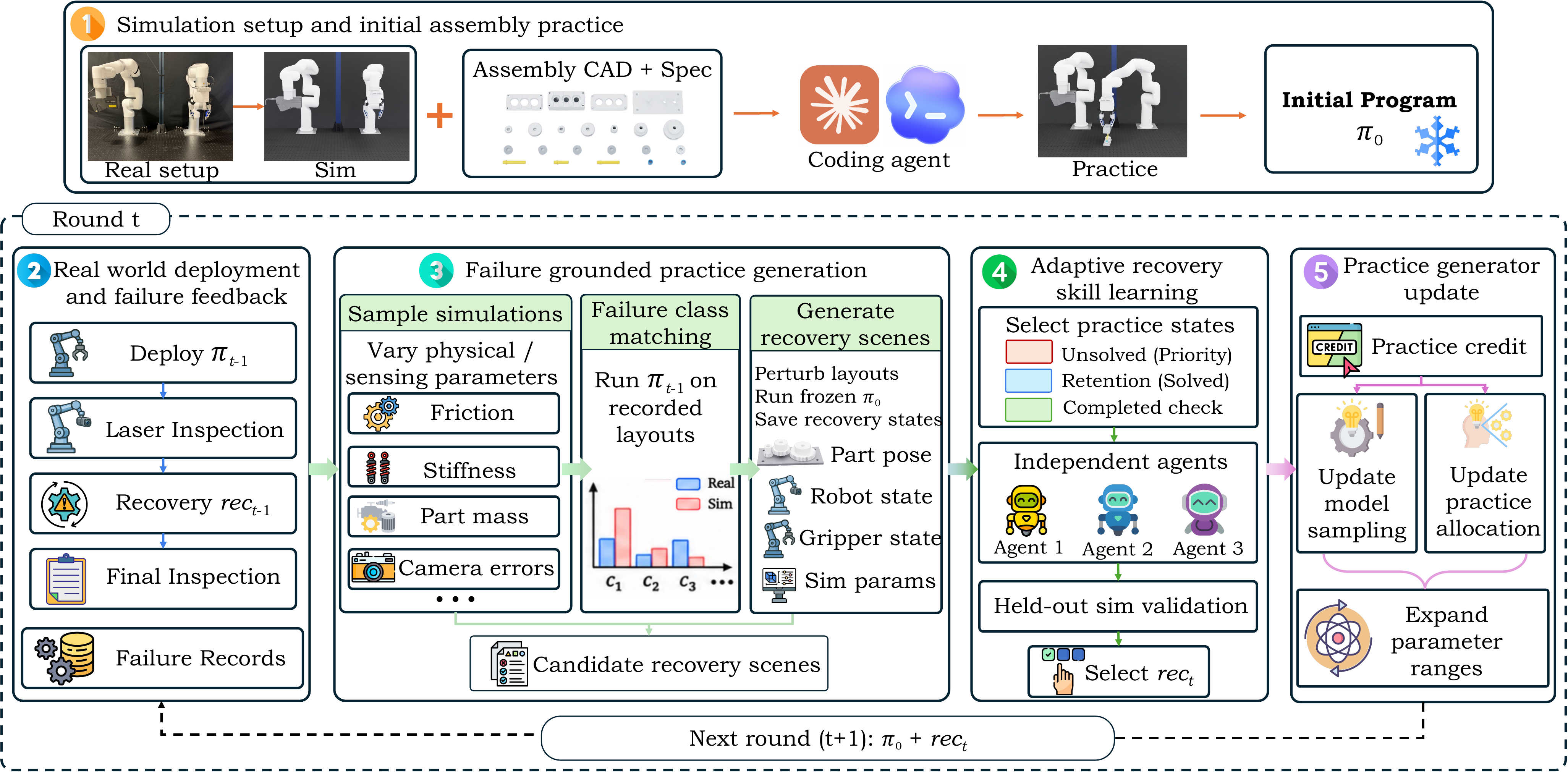}
  \caption{Overview of RePract. (1) A coding agent develops an initial assembly program in simulation built from workstation calibration and task-specific CAD models. (2) Real-world deployment provides RGB-D observations, laser measurements, robot trajectories, and assembly failure records. (3) We sample simulation models with different physical and sensing parameters, select models that match real-world failure classes, and run the frozen initial program from varied layouts to generate recovery scenes. (4) Independent coding agents improve recovery programs on selected practice states, and held-out simulation states select the program for the next round. (5) Practice credit guides simulation model sampling, residual failure counts set practice allocation, and parameter ranges are expanded when needed.}
  \label{fig:method}
\end{figure*}

\subsection{Real-to-Sim-to-Real Learning and Failure Recovery}

Simulation enables scalable learning of contact-rich manipulation,
while differences in physical conditions motivate real-to-sim
adaptation~\cite{tang2023industreal,torne2024reconciling}.
Prior work develops recovery controllers and vision-language
reasoning for handling manipulation failures
~\cite{vats2025recoverychaining,duan2024aha}.
Recent approaches further leverage reconstructed simulation
environments for recovery learning~\cite{liu2026recova},
physical feedback for evaluating simulated repairs
~\cite{hu2026simex}, and deployment failures for policy
refinement and adaptive data acquisition
~\cite{yu2026f4r,lang2026embodirsi}.
RePract focuses on specification-constrained assembly, using
laser-based geometric feedback to identify residual contact
failures, select failure-relevant simulation models, and
adapt recovery practice through subsequent deployment feedback.

\section{Method}
\label{sec:method}

RePract improves assembly recovery through repeated rounds of real-world deployment and simulation practice. An initial assembly program $\pi_0$ is developed in simulation and kept fixed. In round $t$, the deployed system $\pi_{t-1}$ runs $\pi_0$ and uses the current recovery program $\mathrm{rec}_{t-1}$ when needed. Deployment failures guide the selection of simulation models and the generation of recovery practice scenes. Coding agents use these scenes to revise recovery programs, and we compare the resulting candidates on held-out simulation states. The selected program $\mathrm{rec}_t$ is deployed in the next round, whose records guide further practice generation. Fig.~\ref{fig:method} illustrates the overall workflow.

\subsection{Simulation Setup and Initial Assembly Practice}
\label{sec:initial-practice}

\paragraph{Build the Simulation.}
We build an assembly environment in Isaac Sim using the real workstation calibration (Fig.~\ref{fig:method} (1)). The environment includes the robot arms, gripper, cameras, and workspace. For each new task, we import CAD models of the part and fixture and define the assembly goal, geometric tolerances, and initial layouts. The goal specifies the part's target pose relative to the fixture, with tolerances on alignment, seating height, and tilt. Before practice, we check that the parts rest stably, fit at the target pose, and are visible to the cameras. Reference geometry is also prepared for laser inspection. The coding agent also configures the laser inspection by choosing the sensor pose and profiler settings from the tolerance specification, the part geometry, and the surface appearance (Sec.~\ref{sec:hardware and calibration}).

\paragraph{Develop the Initial Program.}
A coding agent writes an assembly program using a shared robot-control API for grasping, alignment, insertion, and release. It runs the program in simulation, reviews execution feedback, and revises the code. During execution, the program uses RGB-D observations, robot state, and force estimates. After practice, we keep the selected program $\pi_0$ fixed. Later rounds develop a separate recovery program using the same observation and control interfaces.

\subsection{Real-World Deployment and Failure Feedback}
\label{sec:failure-feedback}

\paragraph{Deploy and Inspect.}
Each round starts with $M$ deployment episodes from new initial layouts (Fig.~\ref{fig:method} (2)). In the first round, the robot runs $\pi_0$ without a learned recovery program. After $\pi_0$ finishes, the gripper releases the part and the inspection arm scans the assembly with a laser profiler. We compare the scan with reference geometry to measure the part's position, height, and tilt relative to the fixture. If inspection cannot confirm completion, the current recovery program runs, followed by another inspection. These measurements determine the episode's outcome class.

\paragraph{Collect Failure Records.}
Each episode records RGB-D observations, laser measurements, robot trajectories, gripper states, and the final assembly outcome. The remaining contact failures form $\mathcal{F}_t$: episodes in which the robot successfully grasped the part but the final assembly was not seated. For each failure, we estimate the initial layout from the inspection results and observations recorded during grasping. The recorded layouts let us repeat similar assembly attempts in simulation, while the failure classes guide which outcomes to generate for practice.

\subsection{Failure-Grounded Practice Generation}
\label{sec:practice-generation}

We generate recovery practice scenes by running the initial assembly program under different simulation conditions (Fig.~\ref{fig:method} (3)). The generator first selects simulation models that produce failure classes similar to those observed during deployment. In these models, we run $\pi_0$ from slightly varied initial layouts and collect the states where recovery is needed.

\paragraph{Sample and Select Simulation Models.}
We create candidate simulation models by varying physical and sensing parameters, including friction, gripper stiffness, contact offsets, and camera errors. Each parameter setting $\theta$ defines one model. To compare candidates, we run the current deployed system $\pi_{t-1}$ from the same recorded failure layouts in every model and classify the outcomes. When too few layouts are available, we create additional ones by making small changes to the recorded layouts. Each model receives a score based on how well its outcome distribution matches the observed failure classes:
\begin{equation}
S_t(\theta)
= \frac{1}{|\mathcal{F}_t|}
\sum_{f\in\mathcal{F}_t}
\log\frac{n_{\theta,c_f}+\alpha}{n_\theta+\alpha K},
\label{eq:failure-score}
\end{equation}
where $c_f$ is the class of failure record $f$, $n_{\theta,k}$ counts simulated outcomes in class $k$ after a successful grasp, and $n_\theta$ is the total across classes. The $K$ outcome classes include successful seating, and $\alpha$ smooths the estimated class probabilities. We select the highest-scoring models for scene generation.

\paragraph{Generate Recovery Scenes.}
For each selected model, we make small changes to the recorded initial layouts and run the fixed program $\pi_0$. When a run ends in a state that requires recovery, we save the part poses, robot and gripper states, and simulation parameters. These saved states form the candidate recovery scenes. Model selection tests $\pi_{t-1}$, while scene generation runs $\pi_0$ so that practice starts where the recovery program takes over.
When certain failure modes cannot be reproduced through forward simulation, additional recovery scenes can be reconstructed from deployment observations, as detailed in Sec.~\ref{Does Updating the Practice Generator Improve Recovery?}.

\begin{figure*}[t]
  \centering
  \includegraphics[width=1\linewidth]{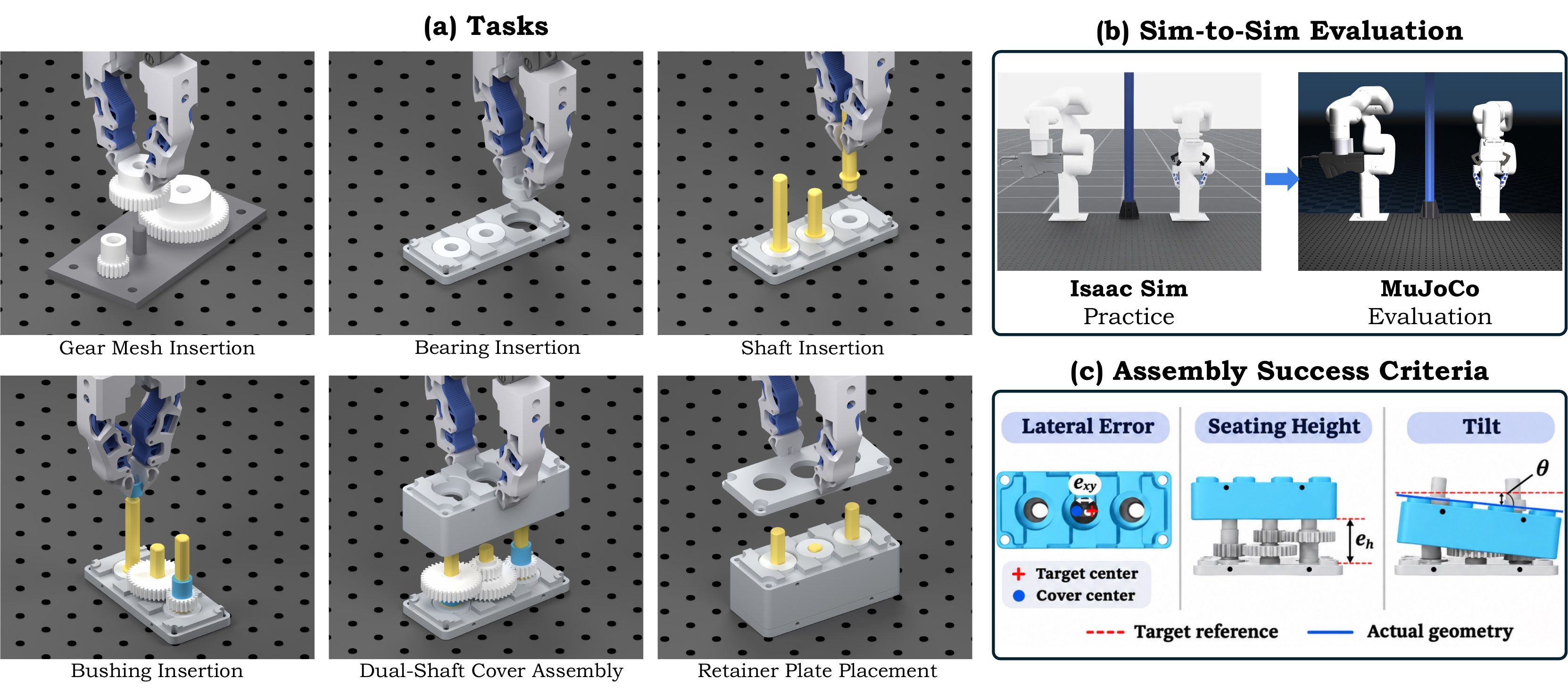}
  \caption{\textbf{Precision assembly tasks and evaluation setup.} (a) Six precision assembly tasks involving gear meshing, component insertion, and cover placement. (b) Sim-to-sim evaluation, where agents practice in Isaac Sim and are evaluated in an independently built MuJoCo environment. (c) Assembly success is determined by task-specific geometric tolerances, including lateral alignment error, seating height, and tilt.}
  \label{fig:tasks}
\end{figure*}

\subsection{Adaptive Recovery Skill Learning}
\label{sec:recovery-learning}

\paragraph{Select Practice States.}
We test $\mathrm{rec}_{t-1}$ on the generated scenes and select $N_{\mathrm{prac}}$ practice states based on the results (Fig.~\ref{fig:method} (4)). Scenes the program cannot solve receive priority, with more states assigned to failure classes that occur more often in $\mathcal{F}_t$. From the second round onward, we also keep some solved scenes to preserve earlier recovery skills.

\paragraph{Preserve Completed Placements.}
Laser inspection may not confirm every completed placement, so recovery can also start from a correctly assembled state. When needed, we include completed placements in practice and require the recovery program to leave them unchanged.

\paragraph{Revise Recovery Programs.}
Independent coding agents receive the same starting recovery program, task description, skill library, failure records, and practice states. Each agent tests and revises its own code within a total budget of $B_{\mathrm{prac}}$ episodes. A practice episode runs one program version from one selected state and provides feedback for the next revision. When completed placements are included, part of each agent's budget is reserved for testing its final program on them.

During execution, the recovery program first uses new observations to check whether assembly is complete. It leaves completed assemblies unchanged and otherwise attempts to move the part to its target and release it. Success is checked after release; disturbing a completed assembly counts as failure.

\paragraph{Validate and Select Recovery Programs.}
Each agent returns one candidate recovery program. We test the candidates and $\mathrm{rec}_{t-1}$ on the same validation layouts, separate from those used to collect failure records and measure final performance. The candidate with the most successful episodes replaces $\mathrm{rec}_{t-1}$ only if it achieves more successes than the previous program. Otherwise, we keep $\mathrm{rec}_{t-1}$. The selected program becomes $\mathrm{rec}_t$ and is used with $\pi_0$ in the next deployment round.

\subsection{Practice Generator Update}
\label{sec:generator-adaptation}

New deployment records show which failures remain after recovery. Together with simulation practice results, they guide the next round of practice generation (Fig.~\ref{fig:method} (5)).

\paragraph{Measure Practice Credit.}
At the start of round $t+1$, we test $\mathrm{rec}_t$ on the practice states used in round $t$. A state is \emph{learned} if $\mathrm{rec}_{t-1}$ failed on it and $\mathrm{rec}_t$ succeeds. Practice credit combines this learning result with the reduction in the real-world frequency of the state's failure class. For state $i$, the credit is
\begin{equation}
U_i = L_i\,
\operatorname{clip}\!\left(
1-\frac{\widehat r_{t+1}(c_i)}{\widehat r_t(c_i)},\,0,\,1
\right),
\label{eq:practice-credit}
\end{equation}
where $L_i$ indicates whether the state was learned, $c_i$ is its failure class, and $\widehat r_t(c)$ is the smoothed fraction of recorded deployment episodes in round $t$ that end in class $c$. We average $U_i$ over practice states generated by the same simulation model to obtain its credit.

\paragraph{Update the Practice Generator.}
The latest failure counts determine how many practice states each class receives. We draw more candidate models near parameter settings with higher practice credit and continue sampling new settings. The next round evaluates these candidates and generates recovery scenes in the selected models using the recorded initial layouts.

\paragraph{Expand the Simulation Search.}
A \emph{coverage gap} occurs when a failure class appears repeatedly in deployment but none of the candidate models produces it. We call it a \emph{transfer gap} when the recovery program learns to solve examples of a failure class in simulation but that class does not become less frequent during deployment. In either case, we expand the simulation parameter ranges to include additional contact, sensing, and robot errors. The expanded ranges remain available in later rounds.

\section{Experiments}

\begin{table*}[t]
    \centering
    \caption{Sim-to-sim assembly success rates on six precision assembly tasks.
    All methods are evaluated on the same 50 held-out initializations per task.}
    \label{tab:sim2sim}
    \small
    \setlength{\tabcolsep}{3pt}
    \renewcommand{\arraystretch}{1.12}
    \begin{tabular*}{\textwidth}{@{\extracolsep{\fill}}lccccc>{\columncolor{repractblue}}c@{}}
        \toprule
        & \multicolumn{2}{c}{CaP-Agent0}
        & \multicolumn{3}{c}{ASPIRE}
        & \textbf{RePract (Ours)} \\
        \cmidrule(lr){2-3}
        \cmidrule(lr){4-6}
        Task
        & GPT-6 Astra
        & Opus 5.5
        & GPT-6 Astra
        & Opus 5.5
        & \shortstack{Opus 5.5\\+ Direct Recovery}
        & Opus 5.5 \\
        \midrule
        Gear Mesh Insertion
            & 15/50 & 35/50 & 26/50 & 37/50 & 40/50 & \textbf{43/50} \\
        Bearing Insertion
            & 0/50 & 0/50 & 0/50 & 1/50 & 5/50 & \textbf{45/50} \\
        Bushing Insertion
            & 5/50 & 2/50 & 18/50 & 33/50 & 34/50 & \textbf{37/50} \\
        Shaft Insertion
            & 19/50 & 27/50 & \textbf{32/50} & 15/50 & 23/50 & 22/50 \\
        Dual-Shaft Cover Assembly
            & 0/50 & 0/50 & 0/50 & 26/50 & 27/50 & \textbf{44/50} \\
        Retainer Plate Placement
            & 17/50 & 26/50 & 18/50 & 23/50 & \textbf{28/50} & 24/50 \\
        \midrule
        \textbf{Mean Success (\%)}
            & 18.7 & 30.0 & 31.3 & 45.0 & 52.3 & \textbf{71.7} \\
        \bottomrule
    \end{tabular*}
\end{table*}

We organize the evaluation around four questions: Q1, how does RePract compare with existing agents on precision assembly tasks? Q2, how do recovery skills improve over successive practice rounds? Q3, can the practice generator learn to produce more effective practice from deployment feedback? Q4, does RePract improve assembly success through real-world deployment and simulation practice?

\subsection{Experimental Setup}

\paragraph{Tasks and Robot Interface.}
We evaluate RePract on six precision assembly tasks (Fig.~\ref{fig:tasks}(a)), including gear mesh insertion from NIST Assembly Task Board \#1 \cite{kimble2020benchmarking} and five component installation tasks from a gearbox assembly. These tasks involve gear meshing, tight-clearance insertion, keyed alignment, and multi-point assembly, with clearances as small as $25\,\mu$m.

The simulated workstation consists of two 6-DoF xArm6 arms. One arm carries a parallel gripper and a wrist RGB-D camera, while the other carries a laser line profiler. A fixed RGB-D camera observes the workspace. Robot programs receive $640\times480$ RGB-D observations, robot state, and contact forces estimated from joint torques. They control Cartesian pose targets, force-guarded linear motions with thresholds up to 15\,N, and gripper actions at 20\,Hz. The laser profiler measures the final assembly after release, providing geometric feedback for subsequent practice.

\paragraph{Simulation Environments.}
We use two simulation environments for controlled sim-to-sim evaluation (Fig.~\ref{fig:tasks}(b)). Initial assembly and recovery practice take place in Isaac Sim, while deployment and evaluation are performed in an independently built MuJoCo environment. Both environments share the robot kinematics, workspace geometry, camera calibration, and task CAD models, but use different contact solvers, actuation models, friction settings, and rendering. The evaluation environment uses fixed physical parameters across all methods. During deployment, RePract receives only robot observations, execution records, and post-release laser measurements, without access to the evaluation simulator's internal state or physical parameters.

\paragraph{Success Criteria.}
Task success is evaluated from the ground-truth pose of the assembled part after the gripper releases it and withdraws. The final configuration must satisfy task-specific tolerances on lateral alignment, insertion depth, and orientation (Fig.~\ref{fig:tasks}(c)). Each episode has a limit of 3,000 control steps, including recovery actions.

\begin{figure*}[]
  \centering
  \includegraphics[width=1\linewidth]{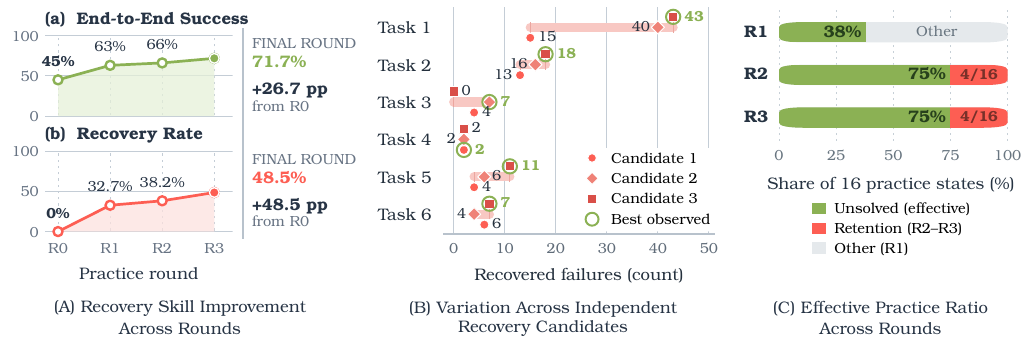}
  \caption{\textbf{Recovery skill improvement and practice effectiveness.} (A) End-to-end success and recovery rate across practice rounds. (B) Variation in recovery performance among three independently trained candidates across six assembly tasks. (C) Effective practice ratio across rounds on gear mesh insertion, showing the proportion of selected states that remain unsolved by the current recovery program.}
  \label{fig:exp23}
\end{figure*}

\subsection{Q1: Does RePract Improve Assembly Success?}

\paragraph{Initial-State Distribution.}
Each task starts with a partially assembled fixture and a loose component placed on the table. The fixture position is sampled uniformly from a $10\times9$\,cm region with a yaw range of $\pm15^\circ$. The loose component is sampled from an $18\times11$\,cm region, reduced to $18\times8$\,cm for the cover and retainer plate. Its yaw varies within $\pm180^\circ$ for the gear, bearing, bushing, and shaft, and $\pm15^\circ$ for the cover and retainer plate. The two components are placed at least 12\,cm apart. Each initialization also determines the depth noise, joint-torque bias and noise, and laser measurement noise. Practice and evaluation follow the same initial-state distribution with separate random seeds.

\paragraph{Baselines.}
We compare RePract against CaP-Agent0 and ASPIRE.
CaP-Agent0 directly generates task programs using either
GPT-6 Astra or Opus 5.5. ASPIRE develops assembly
programs through iterative simulation practice using
the same two models. We also evaluate ASPIRE with
direct recovery, where Opus 5.5 generates recovery
code from the observed failure state without prior
recovery practice in simulation. RePract uses Opus 5.5
for both initial assembly and recovery skill learning.

\paragraph{Evaluation Protocol.}
We separate development, deployment feedback, validation, and held-out evaluation. ASPIRE develops its assembly program using 15 initial layouts in the practice simulator. RePract collects failure feedback from 10 deployment episodes per round in the evaluation simulator and selects candidate programs on 16 held-out states in the practice simulator. After development, we evaluate all methods on the same 50 held-out layouts per task, with one trial per layout. These layouts are excluded from program development, recovery practice, and generator updates. All methods use the same task success criteria and execution limits.

\paragraph{Task Completion.}
Table~\ref{tab:sim2sim} reports assembly success on six tasks with 50 held-out initializations per task. RePract achieves 215/300 successes (71.7\%), outperforming all evaluated baselines. CaP-Agent0 achieves 18.7\% with GPT-6 Astra and 30.0\% with Opus 5.5, while ASPIRE achieves 31.3\% and 45.0\%, respectively. Adding direct recovery to ASPIRE improves its success rate to 52.3\%. RePract further improves upon this strongest baseline by 19.3 percentage points.

\paragraph{Failure Analysis.}
RePract's improvements mainly come from contact failures where the component reaches the target but remains stuck, tilted, or partially seated. In these cases, the recovery program corrects the alignment or placement to complete the assembly. It also rarely disturbs assemblies that the nominal program has already completed successfully. These observations suggest that recovery practice improves contact-rich assembly while preserving existing nominal capabilities.

\begin{figure*}[]
  \centering
  \includegraphics[width=1\linewidth]{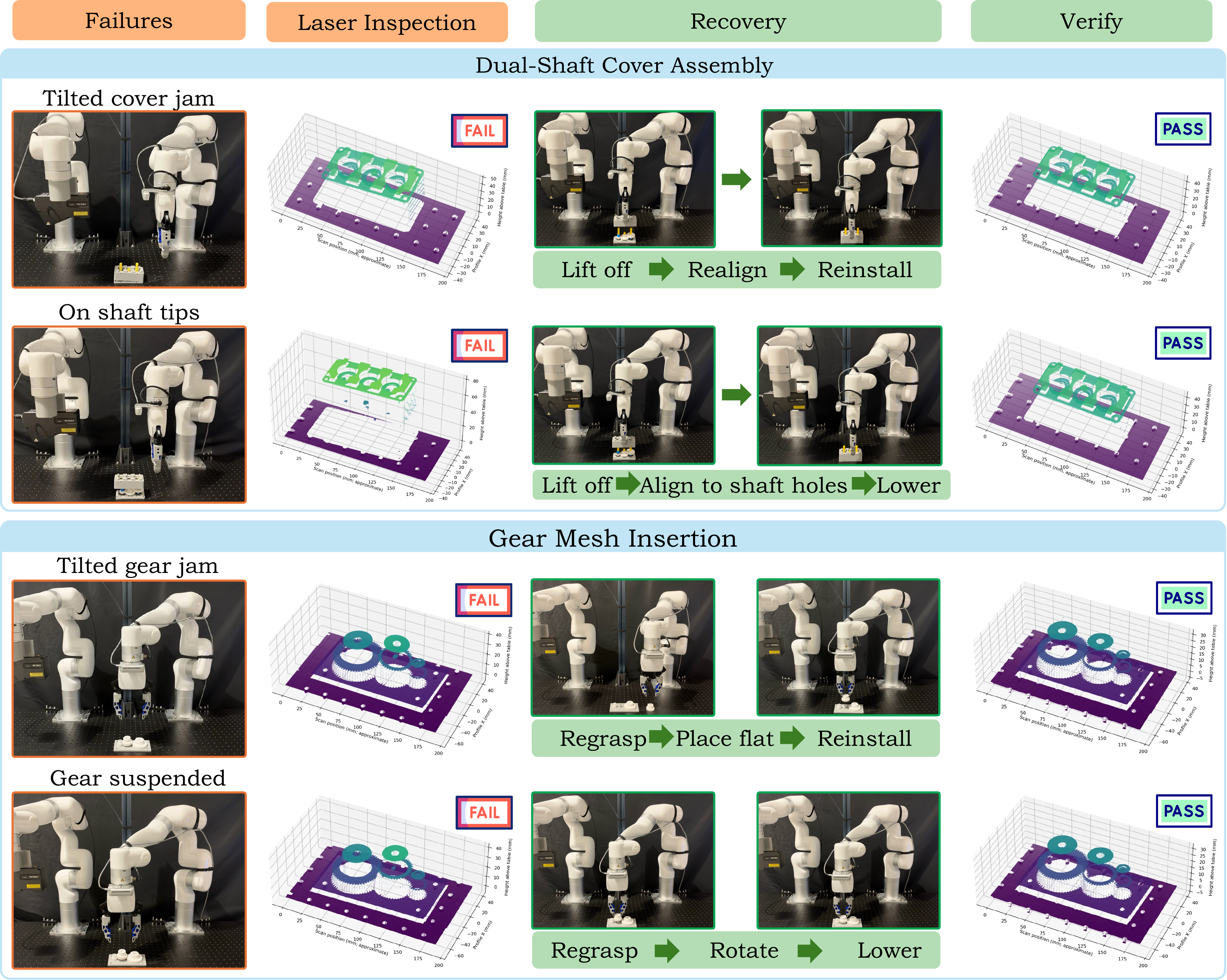}
  \caption{\textbf{Real-world recovery examples.} Four representative assembly failures across Dual-Shaft Cover Assembly and Gear Mesh Insertion. Each example shows the initial failure, laser inspection, recovery actions, and final verification.}
  \label{fig:realworld}
\end{figure*}

\subsection{Q2: Does Recovery Improve with Practice?}

We examine whether successive rounds of recovery practice improve assembly performance and preserve previously acquired capabilities. We keep the initial assembly program fixed and evaluate the recovery programs from each round on the same held-out layouts. As shown in Fig.~\ref{fig:exp23}(A), end-to-end success increases from 45.0\% in R0 to 63.0\% in R1, 66.0\% in R2, and 71.7\% in R3. Similarly, the recovery rate increases from 0\% to 32.7\%, 38.2\%, and 48.5\%, respectively. The first round accounts for most of the improvement, while subsequent rounds retain these gains and further improve recovery performance. This shows that RePract can accumulate recovery capabilities through repeated practice.

We also study the variation across independent recovery practice runs. For each task, three coding agents develop recovery programs from the same inputs and with the same practice budget. Fig.~\ref{fig:exp23}(B) shows substantial differences among the resulting candidates across six tasks. For example, the three candidates recover 15, 40, and 43 failures on Task 1, and 4, 7, and 0 on Task 3. These results show that a single practice run can produce highly variable outcomes, motivating our use of multiple independent candidates and validation-based selection to obtain a more reliable recovery program.

\begin{table}[t]
    \centering
    \caption{Real-world assembly success over 10 trials per
    task. All methods use Opus 5.5.}
    \label{tab:realworld}
    \small
    \setlength{\tabcolsep}{4pt}
    \renewcommand{\arraystretch}{1.15}
    \begin{tabular*}{\columnwidth}
        {@{\extracolsep{\fill}}lcc>{\columncolor{repractblue}}c@{}}
        \toprule
        Task & CaP-Agent0 & ASPIRE & \textbf{RePract} \\
        \midrule
        Gear Mesh Insertion
            & 0/10 & 2/10 & \textbf{8/10} \\
        Dual-Shaft Cover Assembly
            & 0/10 & 1/10 & \textbf{10/10} \\
        \bottomrule
    \end{tabular*}
\end{table}

\subsection{Q3: Does the Practice Generator Improve?}

We examine whether the practice generator can continually provide failure states that the current recovery program cannot yet solve. We evaluate this on gear mesh insertion by measuring the effective practice ratio, defined as the fraction of selected practice states that remain unsolved by the current recovery program. Each round selects 16 states for recovery practice. Starting from R2, four states are reserved for previously solved cases to help retain learned capabilities, leaving at most 12 unsolved states.

As shown in Fig.~\ref{fig:exp23}(C), the effective practice ratio increases from 38\% in R1 to 75\% in R2 and remains at 75\% in R3. The latter two rounds reach the maximum ratio allowed by the retention budget. These results show that the generator continues to provide failures that the current recovery program cannot solve, even as its recovery capabilities improve. By focusing practice on remaining failures while retaining previously solved cases, RePract supports continued recovery learning across rounds.

\subsection{Q4: Does RePract Improve Physical Assembly?}

We evaluate RePract on two real-world precision assembly
tasks: Gear Mesh Insertion and Dual-Shaft Cover Assembly.
All methods use Opus 5.5 and are evaluated on 10
randomly sampled initial layouts per task. RePract
collects physical failure feedback, practices recovery
in simulation, and deploys the updated program after
one round of recovery learning. The hardware setup is described in Sec.~\ref{sec:hardware and calibration}.

As shown in Table~\ref{tab:realworld}, RePract achieves
8/10 successes on Gear Mesh Insertion and 10/10 on
Dual-Shaft Cover Assembly. In comparison, CaP-Agent0
fails all trials on both tasks, while ASPIRE achieves
2/10 and 1/10 successes, respectively. These results
show that simulation-based recovery practice substantially
improves assembly success on physical robots.

Fig.~\ref{fig:realworld} shows four representative
recovery examples. For Dual-Shaft Cover Assembly,
RePract learns to lift and realign a tilted cover or
correct its position when resting on the shaft tips.
For Gear Mesh Insertion, it learns to regrasp and
reposition a tilted gear or rotate a suspended gear
before lowering it into place. Laser inspection
identifies the initial failures and verifies successful
assembly after recovery. These examples show that
RePract learns different recovery strategies for
contact failures rather than simply repeating the
original assembly motion.




\section{Conclusion}

We presented RePract, a framework that uses measured assembly
failures to guide recovery learning through adaptive simulation
practice. RePract generates failure-grounded practice scenarios,
improves recovery skills, and adapts future practice from deployment
feedback. It achieves 71.7\% success across six sim-to-sim assembly
tasks, compared with 52.3\% for the strongest baseline, and
8/10 and 10/10 successes on two real-world tasks after one
recovery round.

\paragraph{Limitations.}
RePract primarily addresses contact failures where a component has reached the assembly location but remains misaligned, tilted, or partially inserted. More complex failures, such as a component falling onto the table or landing upside down, may require reorientation, regrasping, and restarting the assembly process. Handling these cases more reliably would require improving the initial assembly program alongside the recovery program. In addition, our current real-world experiments require manual scene resets between trials. Automating these resets would support longer and more autonomous self-improvement cycles.
\section*{Acknowledgement}

This work was supported by the National Science Foundation, United States [grant numbers 2434519, 2543603].
\section*{LLM Usage Statement}

OpenAI ChatGPT and Anthropic Claude were used to assist with code development, language editing and manuscript polishing. All technical content, analyses, and conclusions were developed and verified by the authors.
{
    \small
    \bibliographystyle{ieeenat_fullname}
    \bibliography{main}
}

\clearpage
\setcounter{page}{1}
\maketitlesupplementary
\appendix

\begin{figure*}[t]
    \centering
    \includegraphics[width=\textwidth]{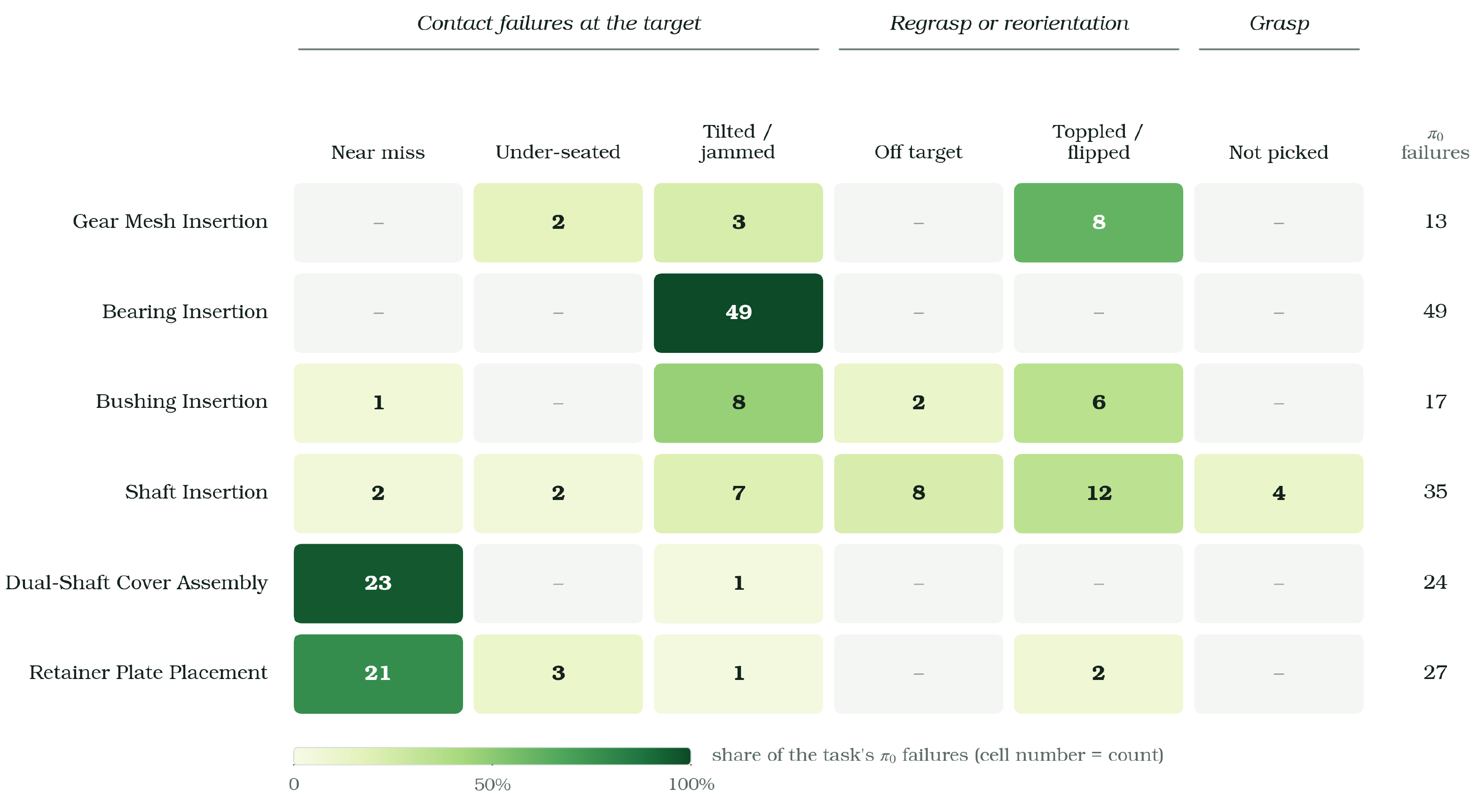}
    \caption{
    Failure mode distribution of the frozen nominal assembly
    program across six precision assembly tasks.
    Each task is evaluated on 50 held-out initializations.
    Failures are categorized according to the part state
    after nominal execution and before recovery.
    Cell values indicate the number of failures, while
    color intensity represents the proportion of each
    failure mode among the task's nominal failures.
    The rightmost column reports the total number of
    nominal failures for each task.
    }
    \label{fig:supp_failure_modes}
\end{figure*}


\section{Failure Mode Analysis Across All Six Tasks}

We analyze the failure modes of the frozen nominal assembly programs
across all six tasks. Each program is evaluated on 50 held-out
initializations, resulting in 165 failures out of 300 trials.
Figure~\ref{fig:supp_failure_modes} shows the distribution of these
failures based on the final part state after nominal execution.

\paragraph{Failure Categorization.}
We classify failures into six categories using the final part pose.
The categories are assigned in the following order:
(1) \textit{Not picked}, when the part moves less than 10\,mm;
(2) \textit{Toppled/flipped}, when the tilt exceeds $60^\circ$;
(3) \textit{Off target}, when the lateral error exceeds 5\,mm;
(4) \textit{Tilted/jammed}, when the tilt exceeds $3^\circ$;
(5) \textit{Under-seated}, when the seating-height error exceeds 3\,mm;
and (6) \textit{Near miss}, for the remaining failed placements.

\paragraph{Failure Distribution.}
Of the 165 nominal failures, 123 (74.5\%) occur at or near
the assembly target, including 47 near misses, 7 under-seated
placements, and 69 tilted or jammed placements.
Another 38 failures (23.0\%) involve parts that are off target,
toppled, or flipped, while only 4 failures (2.4\%) occur during
grasping. Tilted or jammed placements form the largest individual
failure category, accounting for 69 of the 165 failures.

\paragraph{Task-Specific Failure Patterns.}
The failure distributions differ considerably across tasks.
In Bearing Insertion, all 49 nominal failures are classified as
tilted or jammed, with seating-height errors of 5.66--7.24\,mm
and tilt angles of $11.8^\circ$--$42.8^\circ$.
Dual-Shaft Cover Assembly is dominated by near misses
(23 of 24 failures), including 21 placements with lateral
errors of 0.15--0.21\,mm, close to the 0.15\,mm tolerance.
Similarly, Retainer Plate Placement has 21 near misses among
27 failures, involving lateral, height, or tilt deviations.

In contrast, Shaft Insertion exhibits a broader range of
failures. Of its 35 nominal failures, 12 involve toppled or
flipped parts, 8 are off target, and 4 fail during grasping.
Gear Mesh Insertion also has 8 toppled or flipped cases
among its 13 failures. Bushing Insertion contains both
tilted or jammed placements (8 cases) and failures requiring
repositioning or reorientation (8 cases).

These results show that failures at or near the assembly target
account for most unsuccessful nominal executions, while
off-target placements, part reorientation, and grasp failures
remain important sources of failure in several tasks.

\section{Does Updating the Practice Generator Improve Recovery?}
\label{Does Updating the Practice Generator Improve Recovery?}

\subsection{Experimental Setup}

We evaluate how practice generator updates affect recovery performance through a controlled ablation on Gear Mesh Insertion. 
All variants use the same frozen nominal program $\pi_0$, coding agent backbone, skill library, agent instructions, and practice budget. They differ only in how the practice generator selects and updates recovery scenarios.

\paragraph{Environment and Deployment.}
Recovery practice takes place in Isaac Sim, while deployment and evaluation use an independently constructed MuJoCo target environment. Each deployment provides RGB-D observations, robot trajectories, gripper states, and post-release laser measurements. The coding agent and practice generator do not access the target environment's internal states or physical parameters.
Each round collects feedback from $M=10$ new deployment layouts. We use a 3,000-step episode horizon for this controlled study.

\paragraph{Round-wise Comparison.}
All variants begin from a common recovery checkpoint and receive the same deployment feedback within each round.

\begin{itemize}
    \item \textbf{Round 1:} A shared initial practice round produces the recovery program $\mathrm{rec}_1$, selected on held-out simulation states.

    \item \textbf{Round 2:} All variants start from $\mathrm{rec}_1$ and use the same deployment records to generate practice scenarios.

    \item \textbf{Round 3:} All variants start from the Round~2 program produced by Full RePract and receive the same new deployment records.
\end{itemize}

This setup compares generator updates at two shared recovery checkpoints. Each variant uses three independent coding agents with matched practice budgets and the same number of held-out simulation states for selection.

\paragraph{Generator Variants.}
We compare three practice generators:

\begin{itemize}
    \item \textbf{Frozen:} Keeps the simulation models, sampling weights, parameter ranges, and failure-category quotas fixed at their Round~1 values. New practice scenarios are generated by running $\pi_0$ from recorded initial layouts and their perturbations.

    \item \textbf{Frequency-Only:} Uses the same fixed simulation models and sampling weights as Frozen, but updates the practice quotas according to the latest residual failure frequencies.

    \item \textbf{Full RePract:} Updates practice allocation and simulation model sampling using failure-category matching and practice credit. Parameter ranges are expanded when the corresponding conditions are met.
\end{itemize}

\paragraph{Evaluation.}
Each selected recovery program is tested on the same 50 held-out layouts used in the main paper. The nominal program $\pi_0$ executes first, followed by recovery unless post-release laser inspection confirms successful assembly.
Success is determined from the final ground-truth part pose under the 3,000-step horizon. The nominal program succeeds on 37 of the 50 layouts, leaving 13 failure cases.
We report end-to-end success over all 50 layouts and conditional recovery over the 13 nominal failures.

\subsection{Does the Generator Provide Useful Practice?}

\begin{table}[t]
    \centering
    \caption{Effective practice ratio across two controlled comparison rounds. The ratio measures the fraction of selected practice states that the starting recovery program cannot solve. From Round~2 on, one quarter of each practice set is reserved for already-solved retention states. In Round~2, the fixed models of Frozen and Frequency-Only produced only 12 candidate states, all solved. In Round~3, four RePract slots hold constructed upside-down states, and the retention share applies to the remaining 12 slots.}
    \label{tab:supp_effective_practice}
    \small
    \setlength{\tabcolsep}{6pt}
    \begin{tabular*}{\columnwidth}
        {@{\extracolsep{\fill}}lcc@{}}
        \toprule
        Generator & Round 2 & Round 3 \\
        \midrule
        Frozen         & 0/16 & 0/16 \\
        Frequency-Only & 0/16 & 0/16 \\
        \textbf{RePract}
                       & \textbf{12/16}
                       & \textbf{13/16} \\
        \bottomrule
    \end{tabular*}
\end{table}

\begin{table}[t]
    \centering
    \caption{Failure mode distribution of generated practice
    states and nominal failures in the held-out evaluation set.}
    \label{tab:supp_failure_coverage}
    \scriptsize
    \setlength{\tabcolsep}{2.5pt}
    \renewcommand{\arraystretch}{1.15}
    \begin{tabular*}{\columnwidth}
        {@{\extracolsep{\fill}}lcccccc@{}}
        \toprule
        & \multicolumn{6}{c}{Failure Mode} \\
        \cmidrule(lr){2-7}
        Source
        & \shortstack{Tip\\Tilted}
        & \shortstack{Tip\\Flat}
        & \shortstack{Partially\\Inserted}
        & Sideways
        & Inverted
        & Flat \\
        \midrule
        Frozen
        & 0 & 0 & 0 & 0 & 0 & 16 \\

        Frequency-Only
        & 0 & 0 & 0 & 0 & 0 & 16 \\

        RePract
        & 0 & 5 & 7 & 0 & 4 & 0 \\
        \midrule
        \shortstack[l]{Held-out\\Failures}
        & 3 & 2 & 0 & 4 & 4 & 0 \\
        \bottomrule
    \end{tabular*}
\end{table}

We examine whether each generator produces practice states
that the current recovery program cannot solve.
In each round, the generators run $\pi_0$ under their
respective simulation models and collect failure states.
The starting recovery program is then tested on these
states to identify unsolved cases.
Each generator selects up to $N_{\mathrm{prac}}=16$
practice states, prioritizing unsolved cases and retaining
solved cases when additional slots are available.
We measure the effective practice ratio as the fraction
of selected states that the starting program cannot solve.

\paragraph{Effective Practice Ratio.}

Table~\ref{tab:supp_effective_practice} compares the three generators across two rounds.
With the simulation models fixed, Frozen and Frequency-Only produce only flat-lying failure states, all of which the starting recovery program already solves; their practice sets contain no unsolved state in either round, and in Round~2 they hold only 12 states.
Adjusting the class quotas therefore cannot supply new practice when the models cannot produce the needed failure classes.
In contrast, RePract fills every non-retention slot with unsolved states in Round~2 (12/16).
In Round~3, it additionally detects a coverage gap and constructs upside-down states that none of its candidate models produces, reaching 13/16; these states were added outside the retention share, which is therefore three instead of four.
These results show that updating the generator provides practice states that remain challenging for the current recovery program.

\paragraph{Failure Mode Coverage.}
Table~\ref{tab:supp_failure_coverage} compares the
selected practice states in Round~3 with the nominal
failures in the held-out evaluation set.
Frozen and Frequency-Only generate only flat-lying
gears, which the starting recovery program already solves.
RePract generates five flat tooth-tip states, seven
partially inserted states, and four inverted states.
The inverted states are reconstructed from recorded
deployment depth observations because the sampled
simulation models do not reproduce this failure mode.
Compared with the fixed generators, RePract covers more
failure modes and provides more unsolved practice states.

\subsection{Does a Learned Generator Teach a New Student Better?}

We then test whether an updated practice generator can help new
coding agents learn better recovery programs. We compare
the generator from Round~1 with the updated RePract generator
from Round~3. The Round~1 generator keeps its original
simulation models and sampling weights. The Round~3 generator
uses the updated models and includes four inverted-gear
states reconstructed from deployment observations.

Both generators use the same eight recorded deployment
layouts, with four perturbations per layout, and the same
failure-category quotas. Each generator provides 16 practice
states and 16 separate simulation validation states.
We train five independent coding agents for each generator.
All agents start without a previous recovery program and
use the same instructions, skill library, deployment records,
and budget of 20 practice episodes. The practice states
differ between the two groups.

\paragraph{Overall Performance.}
Table~\ref{tab:new_student} reports the performance of
all five agents on the same 50 held-out layouts.
The Round~3 generator increases mean success from
37.4/50 to 40.6/50. The best candidate improves from
39/50 to 43/50, while the selected program improves
from 37/50 to 39/50.

\paragraph{Recovery by Failure Mode.}
The largest improvement occurs in tooth-tip failures.
Across five agents, recoveries increase from 2/25 with
the Round~1 generator to 16/25 with the Round~3 generator.
The updated generator provides tooth-tip and partially
inserted practice states that are absent from the
Round~1 practice set.

Side-standing and inverted failures remain difficult.
Agents using the Round~3 generator recover 1 of 20
cases in each category, while those using the Round~1
generator recover none. These results show that the
updated generator mainly improves recovery from
tooth-tip failures, while side-standing and inverted
failures remain largely unsolved after one practice round.

\begin{table}[t]
  \centering
    \caption{\textbf{Training new agents with different practice generators.} Five independent agents are trained from scratch under identical conditions except for the 16 practice states supplied by each generator. Overall metrics are evaluated on the 50 held-out MuJoCo layouts ($\pi_0$ alone: 37/50, with 13 failures; parentheses report recoveries out of 13). Per-category counts aggregate all 5 candidates over the corresponding held-out failure layouts (3 tilted on teeth, 2 level on teeth, 4 side-standing, and 4 inverted).}
  \footnotesize
  \setlength{\tabcolsep}{5pt}
  \begin{tabular}{@{}lcc@{}}
    \toprule
    & \textbf{Round-1} & \textbf{Round-3 RePract} \\
    & \textbf{Generator} & \textbf{Generator} \\
    \midrule
    Practice states & 16 flat-lying & \begin{tabular}[c]{@{}c@{}}4 inverted, 7 partial,\\5 tooth-tip\end{tabular} \\
    \midrule
    Selected program & 37/50 (0/13) & \textbf{39/50 (2/13)} \\
    Mean of 5 candidates & 37.4/50 & \textbf{40.6/50} \\
    Best candidate & 39/50 (2/13) & \textbf{43/50 (6/13)} \\
    \midrule
    \multicolumn{3}{@{}l}{\textit{Per-category recoveries (across all 5 candidates)}} \\
    \quad Tooth-tip, tilted & 2/15 & \textbf{6/15} \\
    \quad Tooth-tip, level & 0/10 & \textbf{10/10} \\
    \quad Side-standing & 0/20 & 1/20 \\
    \quad Inverted & 0/20 & 1/20 \\
    \bottomrule
  \end{tabular}
  \label{tab:new_student}
\end{table}

\subsection{Recovery Performance Across Rounds}

Table~\ref{tab:roundwise_results} compares the recovery
performance of the three generators in Rounds~2 and~3.
In Round~2, Frozen and Frequency-Only both recover 3 of
the 13 nominal failures, while Full RePract recovers 5,
achieving an end-to-end success rate of 84\%.
In Round~3, both baselines recover 5 nominal failures,
while Full RePract recovers 6, achieving an end-to-end
success rate of 86\% and a recovery rate of 46.2\%.

Full RePract achieves the highest recovery rate in both
rounds. Frozen and Frequency-Only perform identically,
showing that updating failure-category quotas alone
does not improve recovery in this experiment.
Updating the simulation models and practice allocation
provides more useful practice states and improves
recovery performance.

\begin{table}[t]
  \centering
    \caption{\textbf{Round-wise recovery results on Gear Mesh Insertion.} Each program is evaluated on the same 50 held-out layouts ($\pi_0$ alone: 37/50, leaving 13 nominal failures). Recov.\ reports the fraction and percentage of the 13 $\pi_0$ failure layouts recovered.}
  \footnotesize
  \setlength{\tabcolsep}{0pt}
  \begin{tabular*}{\linewidth}{@{\extracolsep{\fill}}lcccc@{}}
    \toprule
    & \multicolumn{2}{c}{\textbf{Round 2}} & \multicolumn{2}{c}{\textbf{Round 3}} \\
    \cmidrule(lr){2-3} \cmidrule(lr){4-5}
    \textbf{Generator} & End-to-End & Recov. & End-to-End & Recov. \\
    \midrule
    Frozen & 40/50 & 3/13 (23.1\%) & 42/50 & 5/13 (38.5\%) \\
    Freq.-Only & 40/50 & 3/13 (23.1\%) & 42/50 & 5/13 (38.5\%) \\
    Full RePract & \textbf{42/50} & \textbf{5/13 (38.5\%)} & \textbf{43/50} & \textbf{6/13 (46.2\%)} \\
    \bottomrule
  \end{tabular*}
  \label{tab:roundwise_results}
\end{table}

\section{How Does Inspection Affect Recovery?}
\label{sec:supp_inspection}

\begin{table}[t]
    \centering
    \caption{Inspection results across 300 nominal executions
    on six assembly tasks, including 165 failed and 135
    successful assemblies. Missed failures are failed
    assemblies classified as complete. False alarms are
    successful assemblies sent to recovery.}
    \label{tab:supp_inspection}
    \small
    \setlength{\tabcolsep}{4pt}
    \begin{tabular*}{\columnwidth}
        {@{\extracolsep{\fill}}lcc@{}}
        \toprule
        Inspection Method
        & Missed Failures $\downarrow$
        & False Alarms $\downarrow$ \\
        \midrule
        Program Self-Check
        & 42/165 (25.5\%) & \textbf{0/135 (0\%)} \\
        RGB-D Verifier
        & 8/165 (4.8\%) & 5/135 (3.7\%) \\
        Laser Inspection
        & \textbf{0/165 (0\%)} & 21/135 (15.6\%) \\
        \bottomrule
    \end{tabular*}
\end{table}

\paragraph{Inspection Accuracy.}
We compare three methods for determining assembly completion
after nominal execution: program self-check, RGB-D verification,
and laser inspection. The program self-check uses a depth
threshold from a single observation or the end-effector
height for Dual-Shaft Cover Assembly. The RGB-D verifier
receives RGB-D observations throughout execution, robot
trajectories, execution logs, and labeled reference examples.
Laser inspection measures the geometric deviations of the
assembled part after release. All three methods are evaluated
on the same 300 nominal executions across six tasks, with
assembly success determined by the ground-truth part pose.

As shown in Table~\ref{tab:supp_inspection}, the program
self-check misses 42 of the 165 nominal failures, while the
RGB-D verifier misses eight. Laser inspection detects all
165 failures but sends 21 successful assemblies to recovery.
All classification errors occur in Dual-Shaft Cover Assembly
and Retainer Plate Placement. These two tasks have lateral
tolerances of 0.15\,mm and 0.32\,mm, respectively.
All three methods correctly classify the outcomes of the
other four tasks.

\paragraph{Measurement Uncertainty.}
Laser inspection confirms assembly completion only when
each measured deviation is within its tolerance by at least
the 95\% measurement error bound. Among the 21 successful
assemblies that are not confirmed, 17 have measurements
near the tolerance limits, one has a fixture registration
failure, and three have measurement errors beyond the
estimated error bounds.

For Dual-Shaft Cover Assembly, the lateral measurement
error bound is 0.051\,mm relative to a tolerance of
0.15\,mm. For Retainer Plate Placement, the corresponding
values are 0.086\,mm and 0.32\,mm. As many nominal
placements lie close to these tolerance limits, small
measurement errors can affect the inspection decision. This criterion prioritizes detecting assembly failures
over avoiding unnecessary recovery calls. It results
in zero missed failures at the cost of sending more
successful assemblies to recovery.

\paragraph{Impact on Recovery Execution.}
We further examine what happens when recovery is invoked
on the 21 successful assemblies that laser inspection
does not confirm. After recovery, 20 assemblies remain
successful and one becomes unsuccessful.
In the latter case, the laser reports a lateral error of
1.77\,mm and a tilt of $2.6^\circ$, compared with the
ground-truth values of 0.26\,mm and $0.19^\circ$.
The recovery program attempts to correct the assembled
part and moves it out of tolerance.

These results show that laser inspection detects assembly
failures that are missed by the RGB-D verifier, particularly
in tasks with small geometric tolerances. Its completion
criterion increases the number of recovery calls, making
the ability to preserve successful assemblies an important
part of recovery performance.

\section{Implementation Details}
\label{sec:supp_implementation}

\begin{figure*}[t]
    \centering
    \includegraphics[width=\textwidth]{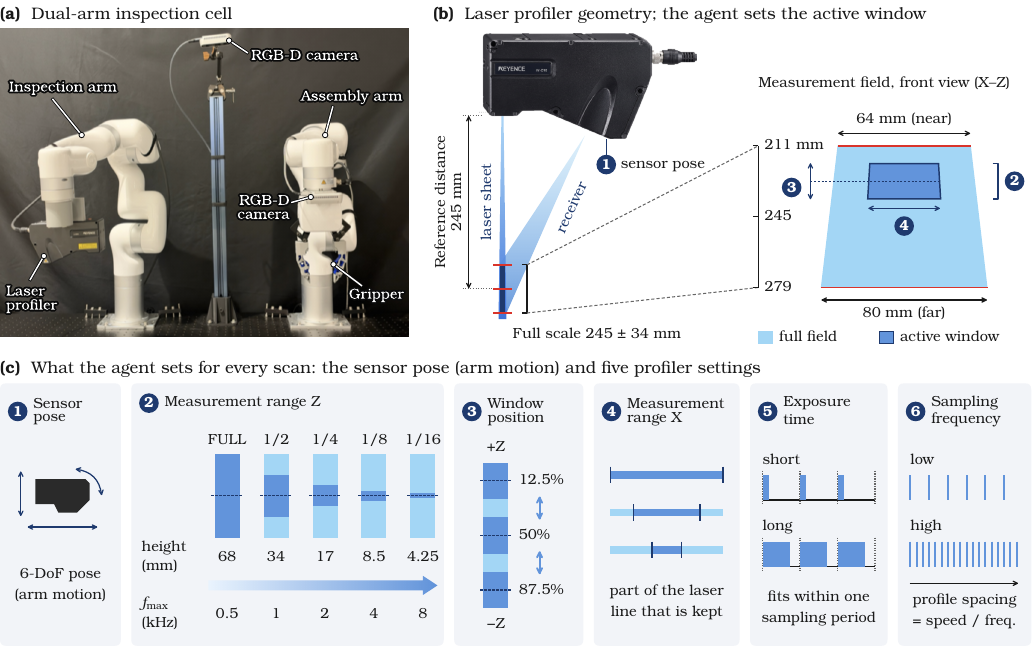}
    \caption{\textbf{Hardware setup and the agent's sensing action space.}
    \textbf{(a)}~Dual-arm cell: an inspection arm with a laser profiler, an
    assembly arm with a gripper and a wrist RGB-D camera, and an overhead RGB-D camera. \textbf{(b)}~Profiler geometry (side view) and its measurement field (front view, X--Z); the agent places an active window inside the full field. \textbf{(c)}~For every scan the agent sets the sensor pose through arm motion and five profiler settings: measurement range Z, window position, measurement range X, exposure time, and sampling frequency. A smaller Z range allows a higher maximum sampling frequency $f_{\max}$.}
    \label{fig:setup}
\end{figure*}

\subsection{Hardware and Calibration}
\label{sec:hardware and calibration}

\paragraph{Robot Workstation.}
Our physical workstation consists of two 6-DoF xArm6 robot arms
(Fig.~\ref{fig:setup}(a)). The assembly arm is equipped with an
xArm Gripper G2 with extended custom fingers, and
carries a wrist-mounted Intel RealSense D435i camera. The inspection
arm carries a Keyence LJ-X8200 laser profiler. A second RealSense
D435i is mounted overhead and observes the workspace.

\paragraph{Laser Profiler.}
The Keyence LJ-X8200 projects a laser sheet and measures a height
profile along the X axis (Fig.~\ref{fig:setup}(b)). It has a
reference distance of 245 mm and a full-scale measurement range of
245 $\pm$ 34 mm (211--279 mm). The profile width grows from 64 mm at
the near end to 80 mm at the far end, with 72 mm at the reference
distance. Each profile contains up to 3,200 points. The nominal
sensor repeatability is 1 $\mu$m along the depth direction and
3 $\mu$m along the profile direction.

\paragraph{Scan Configuration.}
A scan is defined by the sensor pose and five profiler settings
(Fig.~\ref{fig:setup}(c)). The sensor pose is set by moving the
inspection arm. The measurement range Z selects the full window or
1/2, 1/4, 1/8, or 1/16 of it (68, 34, 17, 8.5, or 4.25 mm); a
smaller range allows a higher maximum sampling frequency, from
0.5 kHz to 8 kHz. The window position shifts the active window
within the full range, and the measurement range X keeps part of the
laser line. The exposure time must fit within one sampling period.
The profile spacing along the sweep equals the sweep speed divided
by the sampling frequency.

\paragraph{Agent-Selected Scan Settings.}
The coding agent selects the scan configuration from three inputs: the assembly specification, the CAD geometry of the part and fixture, and RGB-D observations of the surfaces.
\emph{Sensor pose.} The agent places the surfaces that determine
seating height, tilt, and lateral displacement near the reference
distance, orients the laser line across the features to be measured,
and avoids poses where the fixture occludes the laser sheet or the
receiver.
\emph{Measurement range Z and window position.} The active window is
centered on the expected surface height and sized to cover the
height span of the part and the fixture datum, including the
deviations expected in failure states. A smaller window is preferred
when it suffices, since it allows a higher sampling frequency.
\emph{Measurement range X.} The agent keeps the part of the laser
line that covers the part and the datum surfaces.
\emph{Exposure time.} Exposure is chosen from surface appearance:
longer for dark or matte surfaces and shorter for reflective ones,
within one sampling period.
\emph{Sampling frequency and sweep speed.} The profile spacing is
set relative to the tightest tolerance of the task.

After the gripper releases the part and withdraws, the inspection
arm sweeps the profiler over the assembly with the selected
configuration. The scan is registered to the reference geometry, and we compute the lateral displacement, seating height, and tilt of the part relative to the fixture.

\paragraph{Camera Calibration.}
The wrist camera is calibrated using a 
$5 \times 5$ ChArUco board with 40 mm squares 
and 30 mm markers. We estimate the hand-eye 
transformation by minimizing corner reprojection 
errors using factory camera intrinsics. Calibration 
uses 17 robot poses, with four additional poses 
containing 64 corners held out for validation. 
The held-out reprojection RMS error is 0.95 px, 
and the point-to-plane RMS error is 0.68 mm, 
with a maximum error of 1.33 mm.

The fixed camera is calibrated using a 
perspective-n-point (PnP) formulation anchored 
to the calibrated wrist camera model. The 
held-out reprojection RMS error is 0.08 px. 
Further validation using a separate calibration 
board yields a reprojection RMS error of 
0.60 px and a point-to-plane RMS error of 
0.55 mm.

\subsection{Simulation Configuration}

\paragraph{Simulation Parameter Space.}
Each candidate simulation model is defined by a 
set of physical and sensing parameters covering 
joint-torque estimation, gripper actuation, 
contact dynamics, part properties, and camera 
calibration errors. Table~\ref{tab:sim_parameters} 
summarizes the initial and expanded parameter 
ranges used by the practice generator. 
Multiplicative factors are defined relative 
to the nominal simulation configuration.

\begin{table}[t]
    \centering
    \caption{Simulation parameter ranges used by 
    the practice generator. Multiplicative factors 
    are relative to the nominal simulation 
    configuration.}
    \label{tab:sim_parameters}
    \footnotesize
    \setlength{\tabcolsep}{0pt}
    \begin{tabular*}{\linewidth}
    {@{\extracolsep{\fill}}lcc@{}}
        \toprule
        \textbf{Parameter} 
        & \textbf{Initial} 
        & \textbf{Expanded} \\
        \midrule
        Joint torque bias (N$\cdot$m) 
            & 0--3 & 0--6 \\
        Gripper stiffness ($\times$) 
            & 0.4--1.6 & 0.3--1.8 \\
        Gripper force ($\times$) 
            & 0.4--1.6 & 0.2--1.6 \\
        Part friction ($\times$) 
            & 0.5--2.0 & 0.3--3.0 \\
        Finger-pad friction ($\times$) 
            & 0.5--2.0 & 0.2--2.0 \\
        Per-episode friction jitter 
            & 0--0.3 & 0--0.4 \\
        Contact offset variation (mm) 
            & $\pm$0.2 & $\pm$0.3 \\
        Part dimensions ($\times$) 
            & 0.99--1.01 & 0.99--1.01 \\
        Part mass ($\times$) 
            & 0.6--1.6 & 0.5--2.0 \\
        \midrule
        Fixed camera translation (mm)
            & $\leq$3.0 & $\leq$7.5 \\
        Fixed camera rotation ($^\circ$)
            & $\leq$1.0 & $\leq$2.5 \\
        Wrist camera translation (mm)
            & $\leq$1.5 & $\leq$3.75 \\
        Wrist camera rotation ($^\circ$)
            & $\leq$0.5 & $\leq$1.25 \\
        \bottomrule
    \end{tabular*}
\end{table}

\paragraph{Parameter Expansion.}
The practice generator initially samples candidate 
simulation models within the initial parameter 
ranges. When recurring deployment failures are 
not reproduced by the candidate models, or recovery 
skills learned in simulation do not reduce the 
corresponding deployment failures, the generator 
expands the parameter ranges as described in 
Sec.~\ref{sec:generator-adaptation}. The expanded ranges 
remain available in subsequent rounds. Part 
dimension ranges remain unchanged throughout 
the practice process.

\paragraph{Practice and Deployment Environments.}
For sim-to-sim experiments, initial assembly 
practice and recovery learning take place in 
Isaac Sim, while deployment and evaluation are 
performed in an independently constructed MuJoCo 
environment. Both environments share the robot 
kinematics, workspace geometry, camera calibration, 
and task CAD models, but differ in contact solvers, 
actuation models, friction settings, and rendering. 
The physical parameters of the MuJoCo environment 
remain fixed throughout the experiments and are 
not exposed to the coding agents or the practice 
generator. Generator updates modify the sampling 
of practice environments without changing the 
target deployment environment.

\section{Simulated Recovery Skills}

\begin{figure*}[t]
    \centering
    \includegraphics[width=\textwidth]{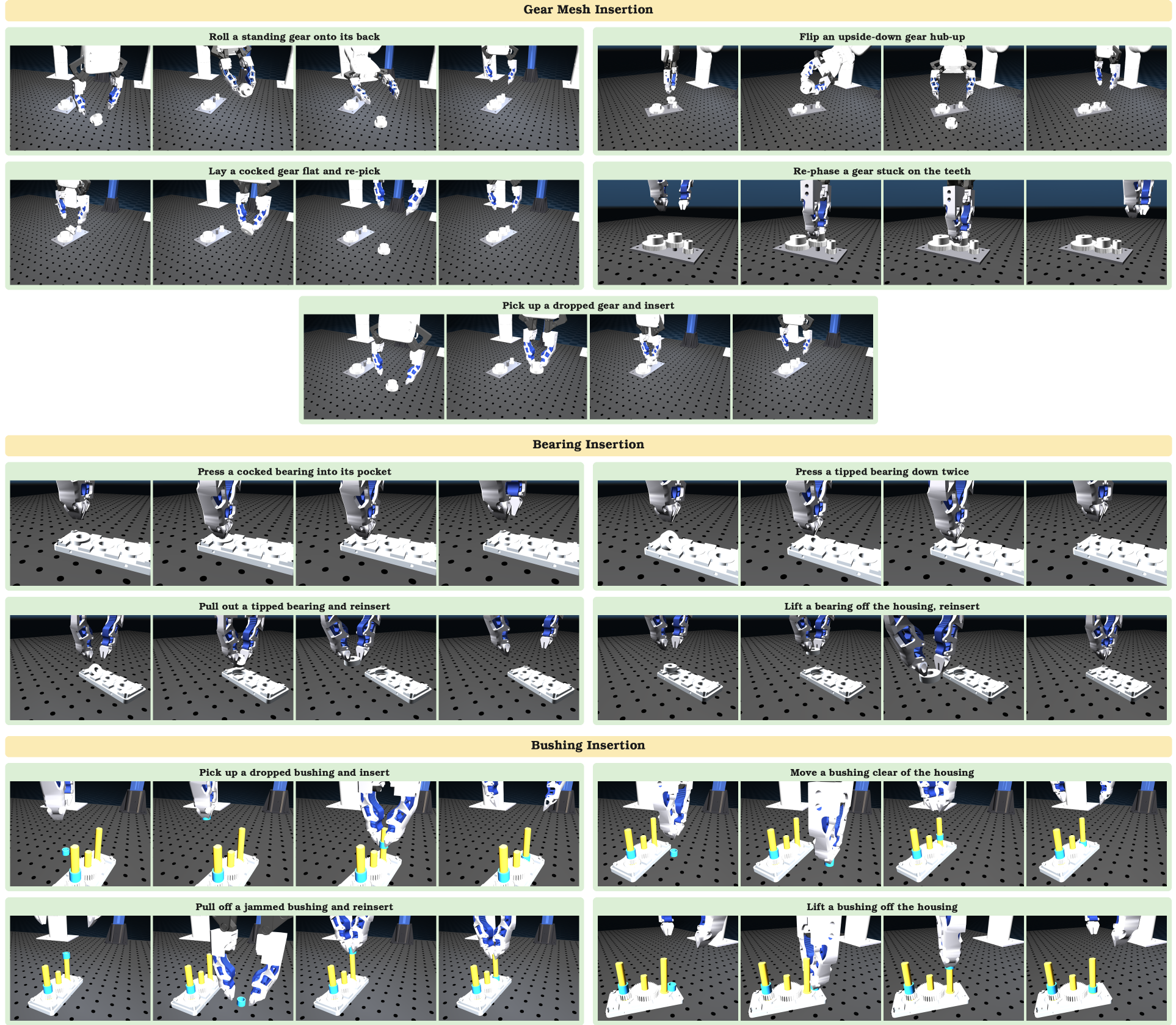}
    \caption{Recovery skills developed through simulation practice
    for Gear Mesh Insertion, Bearing Insertion, and Bushing
    Insertion. Each sequence shows four frames from a
    recovery rollout, from left to right.
    }
    \label{fig:recovery_skills_a}
\end{figure*}

\begin{figure*}[t]
    \centering
    \includegraphics[width=\textwidth]{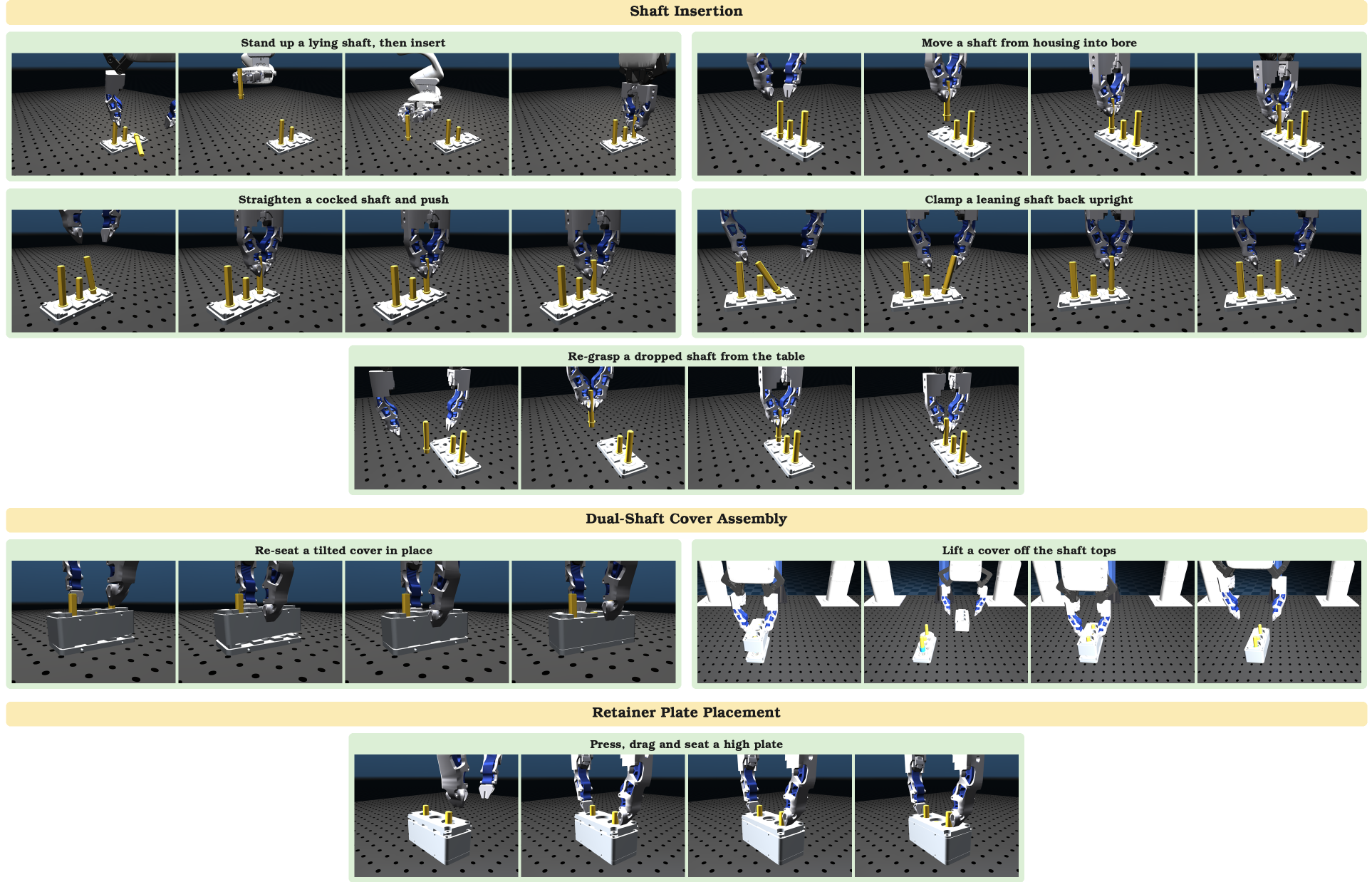}
    \caption{Recovery skills developed through simulation practice
    for Shaft Insertion, Dual-Shaft Cover Assembly, and
    Retainer Plate Placement. Each sequence shows four
    frames from a recovery rollout, from left to right.
    }
    \label{fig:recovery_skills_b}
\end{figure*}

Figures~\ref{fig:recovery_skills_a}
and~\ref{fig:recovery_skills_b} show recovery skills
developed by the coding agents through simulation practice
across all six assembly tasks. Each skill is illustrated
using four frames from a single simulated rollout,
showing the initial failure state, the recovery actions,
and the final assembly state.

The developed skills include regrasping dropped parts,
reorienting overturned parts, correcting tilted placements,
releasing jammed components, and reseating partially
assembled parts. Different recovery strategies are
developed for different failure states within the same task.

\end{document}